\pdfoutput=1
\RequirePackage{amsmath}
\documentclass{fairmeta}
\usepackage[scaled=0.92]{helvet}
\usepackage{url}
\usepackage{amsfonts}
\usepackage{amssymb}
\usepackage{array}

\title{Diffusion Generative Retrieval of Ordered Slates}
\author{Saeid Allahdadian}
\affiliation{Meta}
\abstract{In generative retrieval, the model memorizes the index in its own parameters. In this setting, the recommender stores the catalog in its weights and emits each item directly as a tuple of semantic ID tokens, without an inference time candidate pool. Diffusion is a natural decoder when the entries of a list are chosen jointly. Most earlier diffusion approaches in generative retrieval operate along the identifier levels of a single item and assemble the slate from separate decodes. \textbf{Diff}usion Generative \textbf{R}etrieval of \textbf{O}rdered \textbf{S}lates (DiffROS) transposes this axis. It denoises a canvas that holds the full slate, with a slot for every position. At each identifier level, DiffROS predicts every slot in parallel, conditioned on the request and on the lower levels of all slots. The standard offline objectives, however, are modular in expectation. They score each item separately and add those scores across the slate. Ranking items by their marginals, or separate contributions, therefore already maximizes these objectives. On shared first-level codes, DiffROS orders the two halves of the target better than a next item decoder read out by beam search, which recovers more of the target items. With duplicate handling in both decoders and a slate of one hundred, DiffROS with three repair rounds recovers more targets than the autoregressive decoder with a no-repeat mask, the strongest of four autoregressive decodings, at twelve forward passes rather than three hundred, while that decoder leads in the top ten. At matched capacity and with a slate of one hundred, when neither decoder prevents duplicates, we found that DiffROS recovers close to three times as many targets as an autoregressive slate decoder while its decoding depth remains constant in slate size, with three forward passes rather than three hundred.
}
\date{\today}
\correspondence{Saeid Allahdadian at \email{allahdadian@meta.com}}



\begin{document}
\maketitle
\section{Introduction}
\label{sec:intro}

Recommenders increasingly return a slate of $m$ items, most often through generative retrieval \citep{tiger,onerec,sidhandbook,latte}. Because the slots in a slate interact, there is a case for decoding the whole slate as a single object. Most existing work develops this idea through autoregression across slots, which decodes one slot after another. OneRec flattens the slate and decodes it item after item \citep{onerec,onerecv2}. OGR decodes identifiers position by position under exposure order supervision \citep{ogr}. A family of generative rerankers applies list level objectives to related decoders that have sequential compute cost which grows with slate length \citep{gref,seq2slate,prs,nar4rec,genslaterl,varcontrol}.

Diffusion is a natural decoder for an object whose parts are selected jointly. Within generative retrieval, however, prior work has primarily developed diffusion along another axis. DiffGRM, LLaDA-Rec, and MDGR denoise the identifier tokens of a \emph{single} next item and then assemble a list from beams \citep{diffgrm,lladarec,mdgr}. This is a sound starting point because it keeps the decoder small and inherits the next item training signal already established in the field. It also leaves the slate axis open.

We work with the full canvas of slots, take its transpose, and diffuse it by levels. One prior system already reaches this axis and deserves emphasis. MaskGR uses masked diffusion over semantic IDs for next-item recommendation and can decode two items in parallel \citep{maskgr}. DiffROS differs in decoding ordered slates of up to one hundred positioned items, in committing one residual level across all slots per pass, and in adding duplicate repair.

Two closely related systems study a different question. UniRank \citep{unirank} applies masked diffusion across slate positions, uses full bidirectional attention, and presents a taxonomy of decoding schemes that subsumes ours. It scores a supplied candidate pool by dot product instead of decoding the vocabulary, so every item it emits belongs to that pool by construction; its ablation without latent pool selection generates semantic ID tokens over the vocabulary but, as we read its input definition, still receives the candidate pool. Prompt-to-Slate instead diffuses continuous embeddings and determines identity with nearest neighbor lookup \citep{prompttoslate}; its model therefore never emits an identifier. Our contribution is the open catalog setting, where validity, duplication, and order become measurable, together with a decoder that operates in this setting.

Other systems generate multi-item outputs in different settings. DDBC applies masked discrete diffusion to the residual codes of a bundle's items to complete a partially observed, unordered bundle \citep{ddbc}. HiGR plans a slate autoregressively, one preference embedding per slot, and then beam-decodes each item's residual semantic ID from its plan, so its sequential depth grows with slate size \citep{higr}. GFN4Rec selects items one at a time from a candidate set, excluding items already chosen, and aligns the list probability with a listwise reward \citep{gfn4rec}. List-CVAE decodes all slots of a short slate in one pass from a shared latent and resolves each slot to a catalog item, so its outputs are valid items that may repeat \citep{listcvae}. DiffROS combines a request-conditioned canvas of positioned slots, residual semantic IDs decoded without a candidate set, and a decoding depth that does not grow with slate size.

Evaluation is the harder half of the problem. The generative retrieval systems named above are evaluated mainly with objectives that sum terms computed for each item, and such objectives are maximized by selecting items from their marginals alone. This is the probability ranking principle \citep{robertson1977,gordonlenk1992,chenkarger2006}. Section~\ref{sec:modularity} restates its finite cutoff form because it predicts the measurements that follow.

Two evaluation findings accompany this result. First, the usual order aware metric, as commonly implemented, gives credit to a repeated correct prediction at every rank where it appears. When we instead use a variant that credits each target once, the ranking reverses and the other decoder appears to win. This result belongs to a broader line of reality checks on offline evaluation \citep{krichene2020,dacrema2019,nbrcheck,sidtokenizereval,benigni2026,volodkevich2024}. Second, the decoders also differ in how they arrange items. On shared first-level codes, DiffROS orders the two halves of the target better than beam search (Section~\ref{sec:ordering}).

\section{DiffROS: Masked Diffusion over a Slate}
\label{sec:method}

\begin{figure}[tb]
\centering
\includegraphics[width=\linewidth]{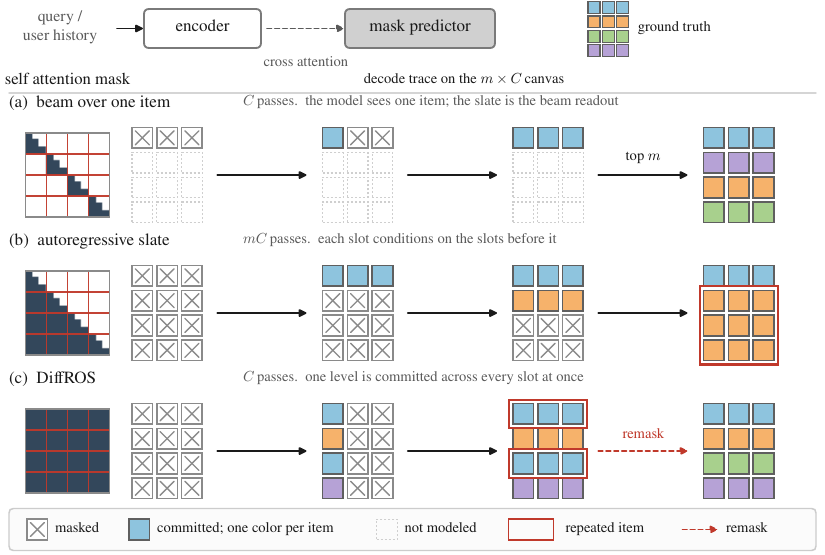}
\caption{Three factorizations of one $m \times C$ canvas at $m = 4$ and $C = 3$. Rows are slots, and columns are identifier levels. Each color denotes one item, and the reference slate at the top right gives the target order.}
\label{fig:architecture}
\end{figure}

DiffROS operates on a canvas as a masked discrete diffusion decoder, and it uses full bidirectional attention (Figure~\ref{fig:architecture}). Every position begins masked. On each forward pass, the model predicts all positions simultaneously. It commits a subset and returns the remaining positions to the mask. The commit scope defines this subset. We write $T$ for the number of denoising steps and use $T \geq 1$ with level scope. Thus, one pass or more commits a complete identifier level across all slots. Confidence determines the commitment order only when $T > 1$ \citep{proximitybias,parallelsamplers}. An optional remask repair procedure then runs for $r$ rounds. It reopens any slot that contains an already emitted identifier and predicts the slot again while excluding that identifier \citep{medlm}. Throughout decoding, the model cross attends to a frozen request encoding. The model itself serves as the index, and no downstream model component resolves its output to an item \citep{prompttoslate}. Consequently, an emitted identifier may name no item, while a duplicate consumes a slot without adding an item. We measure and report them in Section~\ref{sec:results}.

We represent a slate of $m$ items as a canvas. Each item has a residual quantized semantic identifier with $C$ levels, and each level has a codebook containing a few thousand entries on the internal corpus and 256 on the Amazon categories. The resulting canvas is an $m \times C$ grid, and we flatten it in row major order to obtain $mC$ positions. As an example, herein, on the internal corpus, $C = 3$; on the Amazon categories, $C = 4$, using an RQ-VAE tokenizer following \citet{tiger}, with three residual levels and a fourth token that disambiguates collisions, trained with AdamW at a learning rate of $10^{-3}$.

The canvas presents two distinct axes: levels and slots. The chosen tokenizer in this study makes levels residual by construction, and parallel prediction therefore conflicts with it. This produces a factorization error that is structural, not a scheduling artifact \citep{imdm,chainrule}. Slots present a different case. They are exchangeable except for the order imposed by the target. Most diffusion decoders for generative retrieval have parallelized the level axis \citep{diffgrm,lladarec,mdgr}. Related work accommodates this choice with non residual parallel codes \citep{rpg,orderagnostic} or with decoding schedules that allocate steps unevenly across depth \citep{hmar}. In DiffROS, we instead preserve the level axis and parallelize the slot axis. SoundStorm uses the same coarse-to-fine schedule over residual codebook levels for audio, predicting all time positions in parallel \citep{soundstorm}; we apply it to the slots of a slate.

DiffROS specifies a distribution over slates through a forward process that masks the canvas and a reverse process that reconstructs it \citep{d3pm,mdlm,ouclean,llada}. The canvas has two axes, so the forward process assigns a distinct rate to each identifier level. We have $x_0$ for the clean canvas and $x_t$ for its partially masked version at noise level $t \in [0,1]$, and $x^{j\ell}$ for the entry at slot $j \in \{1,\dots,m\}$ and level $\ell \in \{1,\dots,C\}$. Let $u$ denote the encoded request and $\theta$ the decoder parameters and $\pi_\ell : [0,1] \to [0,1]$ denote this rate, nondecreasing with $\pi_\ell(0) = 0$ and $\pi_\ell(1) = 1$:
\begin{equation}
\label{eq:forward}
q_{t|0}(x_t \mid x_0) \;=\; \prod_{j=1}^{m}\prod_{\ell=1}^{C} q_{t|0}\!\left(x_t^{j\ell} \mid x_0^{j\ell}\right),
\qquad
q_{t|0}\!\left(x_t^{j\ell} = \mathrm{M} \mid x_0^{j\ell}\right) \;=\; \pi_\ell(t),
\end{equation}
Thus, each position is independently preserved or replaced by the mask token $\mathrm{M}$. Setting $\pi_\ell(t) = t$ for every level recovers the isotropic process used for language \citep{llada}. By contrast, setting $\pi_\ell(t) = \mathrm{clip}\left(Ct - (C-\ell),\, 0,\, 1\right)$ masks levels sequentially. Its reverse resolves levels in the same order as the level scoped commit used during decoding, where level $\ell$ is resolved across all $m$ slots before level $\ell+1$ begins. Commit scope thus selects the forward process whose level order the sampler follows; it is not an unconstrained decoding heuristic. Our training masks are not sampled from either schedule above. Instead, they arise from on policy coherent noising, as described in Appendix~\ref{app:construction}.

Two properties transfer from the isotropic case, and we use both. The conditional estimated by the network depends on $x_t$ only through its unmasked entries, whose values equal those in $x_0$. It is therefore independent of $t$, and the mask predictor requires no time input \citep{ouclean}. Moreover, with $\pi_\ell(t) = t$, the masked cross entropy is
\begin{equation}
\label{eq:elbo}
\mathcal{L}(\theta) \;=\; -\,\mathbb{E}_{t,\,(u,x_0),\,x_t}
\left[\;\frac{1}{t}\sum_{j=1}^{m}\sum_{\ell=1}^{C}
\mathbf{1}\!\left[x_t^{j\ell} = \mathrm{M}\right]
\log p_\theta\!\left(x_0^{j\ell} \mid u,\, x_t\right)\right]
\end{equation}
This objective upper bounds $-\mathbb{E}\log p_\theta(x_0 \mid u)$, the negative log likelihood of the slate conditioned on the request \citep{mdlm,ouclean,llada}. We do not sample training masks from Equation~\eqref{eq:forward}. Following \citet{diffgrm}, we first run a single pass over the fully masked canvas $x_1$ to obtain a predictive distribution at each position. We define the difficulty of position $(j,\ell)$ as $\delta^{j\ell} = 1 - \max_{v} p_\theta(v \mid u, x_1)$, where $v$ ranges over the codebook entries at that level. Let $\sigma$ rank the $mC$ positions from most to least difficult. View $k$ then masks the $\nu_k$ most difficult positions,
\begin{equation}
\label{eq:ocn}
\mathcal{M}^{(k)} \;=\; \{\sigma(1), \ldots, \sigma(\nu_k)\}, \qquad \nu_1 < \cdots < \nu_R,
\end{equation}
which yields nested masked sets and progressively more visible context. The objective averages the masked cross entropy across views, $\mathcal{L} = \frac{1}{R}\sum_{k=1}^{R} \mathcal{L}^{(k)}$, where $R$ is the number of views and we use $R = 4$. The scheme has two features that matter below. First, the model selects the masked set, so the mask distribution depends on $\theta$. Second, the relevant coverage grows with the canvas. An $mC$ position canvas contains $mC\,2^{mC-1}$ distinct target and context pairs, of which random masking reaches a vanishing fraction.

The decoders are trained against Equation~\eqref{eq:elbo}, subject to two departures that affect its interpretation. Our masking draws a fixed count per view rather than an independent coin per position. In addition, our default loss reduction weights positions equally rather than weighting views by $1/t$. This choice trades the bound for a redistribution of gradient across mask ratios. Appendix~\ref{app:construction} presents the reverse process, the bound and both departures; Appendix~\ref{app:estimates} gives the quantity estimated by each of the three factorizations.

The same distinction determines the scope of each commit, or how broadly the commit acts. At matched compute, committing one identifier level at a time across all slots outperformed globally committing arbitrary canvas positions in our measurements. We think this behavior is also dependent on the residual-based tokenizer and might be different if other method would be used. On the internal corpus, we measured a loss of about 15\% of recall for item scoped commits and about 6\% for globally scoped commits. On Amazon at $m = 3$, the same substitution is also worse. This effect belongs to the diffusion schedule alone, because level order is inherent to a causal decoder.

The item isolated factorization is $I_m \otimes \mathrm{tril}(C)$, and its critical path has $C$ function evaluations. The autoregressive factorization across the slate is $\mathrm{tril}(mC)$, and its path has $mC$ evaluations. DiffROS has a path of $C$, or $4C$ under three rounds of remask repair.

The item isolated decoder contains no slot structure. A single beam search over one item identifier prefix constructs the slate from its $m$ highest scorings, and beam width affects parallel width rather than critical path length. This baseline is strong by construction. We train each slot independently against its own slate target, so beam search over the resulting conditional approximates the marginal over slate membership. Section~\ref{sec:modularity} shows that the standard metrics reward this marginal.

At $T = 1$ with level scope and no repair, the sampler draws exactly from the model distribution below, which factorizes across levels. Let $x_0^{\cdot,<\ell}$ denote all positions at levels below $\ell$, across every slot. Each pass produces one categorical distribution per position. We sample the $m$ codes at level $\ell$ independently, without a uniqueness constraint or shared randomness. Sampling the slots independently makes the sampler draw from this product:
\begin{equation}
\label{eq:decode}
p_\theta(x_0 \mid u) \;=\; \prod_{\ell=1}^{C} \; \prod_{j=1}^{m} \; p_\theta\!\left(x_0^{j\ell} \;\middle|\; u,\; x_0^{\cdot,\,<\ell}\right).
\end{equation}
In all reported results, both slate decoders take the per-position argmax instead of sampling, unless sampling is stated. This factorization is a modeling assumption: it defines the model's distribution, not the true reverse conditional of the data, which can couple slots revealed together. Viewed level by level, this distribution forms a chain of $C$ blocks. This is the stated depth property. Within each block, the slots are conditionally independent given the request and committed lower levels. This independence follows because the model defines a product over slots at that level. Bidirectional attention thus provides conditioning on the lower levels of every slot, but no conditioning between slots at the same level. Repair breaks this factorization because the selector in Appendix~\ref{app:estimates} conditions on the realized sample and couples slots. At $T > 1$ the decoder commits a subset of a level at a time, so positions committed later condition on positions committed earlier at the same level, and the subset chosen is itself random. The intermediate canvases are then latent variables, and marginalizing them replaces the product by a sum of products, which no longer factorizes across slots.

\paragraph{Why masked diffusion rather than a level-wise parallel decoder.} A level-wise parallel decoder trained with teacher forcing sees every slot revealed below level $\ell$ and every slot masked from $\ell$ upward, so it has no trained conditional for one slot given other slots at its own level. Training on partially revealed canvases (Equation~\eqref{eq:ocn}) supplies these conditionals, and because the predictor needs no noise-level input, one checkpoint serves both one pass per level and repair. With one pass per level and no repair, DiffROS has the level-wise factorization and trails the duplicate-aware autoregressive decoder on recall@100; with repair, which re-predicts each reopened slot given the realized slate, it leads at cutoff one hundred, while that decoder leads in the top ten (Table~\ref{tab:additional-natural}). Whether a fixed reassignment rule could match repair is left open in the Limitations.

\section{Modularity of the Standard Objectives}
\label{sec:modularity}

Which of these factorizations the standard metrics can favor is decided by the objective rather than by the decoder. The two objectives commonly reported in this field share a property that determines what they can measure. This property is \emph{modularity}. For both $\mathrm{recall}@K$ and $\mathrm{nDCG}@K$, the expected objective is a sum with one term for each selected item, and each term depends only on that item and, for $\mathrm{nDCG}@K$, its rank. The objective therefore cannot depend on which items appear together. Two consequences follow. The optimal set of size $K$ contains the $K$ items with the largest per item weights, and any dependence among the targets is thus integrated into a univariate marginal before the objective observes it. The rank discount in $\mathrm{nDCG}@K$ merely reweights these per item terms, so it provides sensitivity to sorting but not to coupling. Appendix~\ref{app:modularity} gives more information.

This result is the probability ranking principle. \citet{robertson1977} derives it under exactly such a modularity assumption on utility. \citet{chenkarger2006} note that ranking by probability of relevance is provably optimal for the expected number of relevant documents near the top, and show that when a user needs only a few relevant documents this ranking can reduce the chance of finding any, while \citet{gordonlenk1992} establish the formal conditions. These known results concern ranking policies over scored candidates. We use them to predict and then measure the behavior of a decoder with no candidate set. Here, the ranking policy is instead a decoding procedure over an open catalog. Exact scoring of the item marginal for the top $K$ items is Bayes optimal for both metrics. Beam search over identifier prefixes is a lossy realization of this scoring because prefix pruning can discard a positive item when its prefix probability falls below the beam \citep{bear}. Evaluating a joint decoder by whether it beats beam on these metrics does not test the mechanism that the decoder was designed to express.

The same marginal that these objectives reward is what the next item baseline estimates. Trained with the item isolated mask and no slot embedding, every slot receives identical context, so that decoder reduces to maximum likelihood estimation of a single categorical over items, fitted with $m$ samples per request, and a beam of width $m$ returns its top $m$ modes. Appendix~\ref{app:estimates} gives the derivation. The baseline is therefore aligned with the evaluation by construction, and, estimated well, it would beat joint slate factorization on both metrics. This argument concerns ideal ranking policies; which trained decoder wins remains an empirical question.

\section{Experiments}
\label{sec:results}

\subsection{Corpora and Target Construction}
\label{sec:setup}

We use Amazon Reviews 2023 \citep{amazon2023} as the public benchmark, and include three of its categories: CDs and Vinyl, Video Games, and Industrial and Scientific. We follow the preprocessing of \citet{lladarec}. We key items on their parent identifier, keep only each user's earliest interaction with a repeated item, and apply iterative bilateral five core filtering to a fixed point. We use a leave $N$ out split, where each user's last $N$ interactions form the test slate. These slates are synthetic because the consecutive purchases were never displayed together, so we make no claim about structure across slots from this corpus. We evaluate users with at least $3N+1$ interactions because training requires this. This choice restricts the evaluation to heavier users and limits the slate size. We include only $m = 1$ and $m = 3$ for this corpus.

We use a large scale search retrieval corpus of users and items as the second corpus. Its target consists of the top $m$ candidates from a teacher ranker among the candidates that carry a semantic identifier. Because this is a distillation target, we make no claim about accuracy or preference from this corpus. It does support a controlled comparison. The comparison decoders share a tokenizer, encoder, training window, and parameter count, and their parameter counts differ by under a hundredth of a percent. The decoders differ in their factorization and in the training objective it implies: the autoregressive and beam decoders average cross entropy over target tokens, and DiffROS averages masked cross entropy over its views. Each decoder is trained for one pass over the same training window and scored at its final checkpoint on a held-out evaluation day; no checkpoint is selected on evaluation data. On this corpus no decoder constrains its output to valid identifiers. An emitted identifier becomes an item only through lookup in an inverted index. A distinct count therefore counts identifiers and provides an upper bound on item diversity.

We derived two target constructions for distinct experiments. The \emph{natural} construction takes the corpus directly and uses the teacher's top $m$ in the teacher's order. We use it for the scaling and compute cost measurements. The \emph{bimodal} construction selects the best $m/2$ and worst $m/2$ candidates, and it places the best half before the worst half to create a deliberate discontinuity at the midpoint. This construction gives an order instrument that is sensitive to a detectable order signal. On a top $m$ target, adjacent ranks induce nearly identical conditionals. Here, the first and last slots differ maximally, by roughly a factor of four in mean teacher relevance. The construction is deliberately favorable to a decoder with slot structure. It is not favorable under the standard metrics because both halves remain targets. An order free set metric scores the decoders identically regardless of emitted order, so the discriminator is order sensitive.

We key each construction in two ways: by the teacher's relevance score and by the placement that the production stack assigns to the candidate. They therefore cover a different population, and we interpret only comparisons within each table. Order statistics of this kind have precedent in set ordering, where the set is given and selection does not arise \citep{posdiff}. The primary order instrument uses a half split. For each decoder, we partition its emitted slate at its own midpoint, average the target indices of recovered items on each side, and take their difference. A decoder that reproduces the target order reads low and then high. We score the instrument at the first identifier level and interpret it as a within decoder contrast; differences between decoders are descriptive only (Table~\ref{tab:matched}), and Section~\ref{sec:ordering} compares decoders on shared units. Appendix~\ref{app:tables} lists every instrument and its qualification, grouped by modularity in Table~\ref{tab:instruments}.

\subsection{Results on Standard Metrics}

We first compare all four decoders on standard ranking metrics on the internal corpus with same decoder depth and measure recall at thirty. The resulting ordering is unambiguous and disfavors the joint decoder, since beam over one item leads every slate factorization while also matching the lowest sequential depth of the four (Table~\ref{tab:matched}).

\begin{table}[tb]
\centering
\footnotesize
\caption{At $m = 30$ two bimodal constructions were used as targets keyed on relevance ($\mathcal{T}_{\mathrm{rel}}$) and on placement ($\mathcal{T}_{\mathrm{pos}}$). The last three columns report the decoder's own half split gap at the first two identifier levels and at an exact identifier match. Each gap is computed over that decoder's own recovered items, so differences between decoders' gaps are descriptive only.}
\label{tab:matched}
\setlength{\tabcolsep}{4.5pt}
\begin{tabular}{llrrrrrr}
\toprule
Target & Arm & Recall & dist & NFE & $p_1$ gap & $p_2$ gap & $p_3$ gap \\
\midrule
$\mathcal{T}_{\mathrm{rel}}$ & Beam over one item & .085372 & 30.00 & 3 & $+0.323$ & $+1.049$ & $+2.333$ \\
& Autoregressive slate & .013840 & 2.42 & 90 & $+0.061$ & $+0.261$ & $+0.432$ \\
& DiffROS ($r{=}0$) & .017602 & 6.28 & 3 & $+2.258$ & $+3.568$ & $+6.292$ \\
& DiffROS ($r{=}3$) & .029734 & 20.97 & 12 & $+2.301$ & $+3.686$ & $+8.645$ \\
\midrule
$\mathcal{T}_{\mathrm{pos}}$ & Beam over one item & .096243 & 30.00 & 3 & $+0.258$ & $+1.074$ & $+1.825$ \\
& Autoregressive slate & .012573 & 2.33 & 90 & $+0.024$ & $+0.210$ & $+0.268$ \\
& DiffROS ($r{=}0$) & .014409 & 7.76 & 3 & $+2.945$ & $+3.592$ & $+5.421$ \\
& DiffROS ($r{=}3$) & .026195 & 23.32 & 12 & $+2.965$ & $+3.574$ & $+8.155$ \\
\bottomrule
\end{tabular}
\end{table}

On the Amazon categories, for a single item, using a matched evaluator and no beam, DiffROS reaches parity with the autoregressive decoder and has zero duplicate rate (Table~\ref{tab:amazon}). We interpret this result as it supports that the tokenizer, encoder, and single item decoding are sound. At $m = 3$, the autoregressive decoder leads on two of the three categories and DiffROS leads on the third.

\begin{table}[tb]
\centering
\footnotesize
\caption{Amazon categories at $m = 3$, reporting recall at cutoff $m$. Last column as a soundness gate, DiffROS's recall as a multiple of the autoregressive decoder's recall at $m = 1$.}
\label{tab:amazon}
\setlength{\tabcolsep}{6pt}
\begin{tabular}{lrccr}
\toprule
& & \multicolumn{2}{c}{$m = 3$} & $m = 1$ \\
\cmidrule(lr){3-4}\cmidrule(lr){5-5}
Category & $n_{\mathrm{test}}$ & Autoregressive slate & DiffROS & $\times$ AR \\
\midrule
CDs and Vinyl & 42{,}768 & $.00241$ & $.00253$ & 1.01 \\
Video Games & 21{,}048 & $.00554$ & $.00455$ & 1.17 \\
Industrial and Scientific & 10{,}253 & $.00280$ & $.00228$ & 1.03 \\
\bottomrule
\end{tabular}
\end{table}

\begin{figure}[tb]
\centering
\includegraphics[width=4.2in]{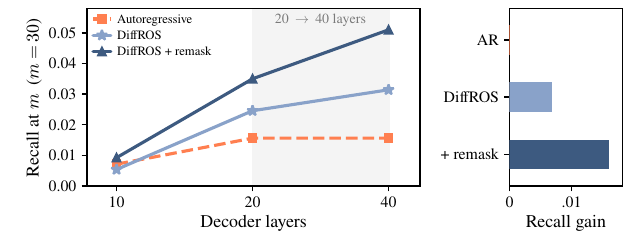}
\caption{Recall for a fixed $m$ and varied capacity. Right: the change in recall from twenty to forty layers. The forty-layer cells use a smaller batch and a longer warmup, the repaired forty-layer cell uses three repair rounds (one at twenty), and the autoregressive decoder has no slot embeddings in these runs. The ten-layer cells were trained on a shorter window with a shorter warmup, and all cells were evaluated on an earlier day than Table~\ref{tab:m-progression}, so their values are not comparable with that table.}

\label{fig:capacity}
\end{figure}

Next we test scalability in capacity and slate size. We compare the decoders across decoder depths of ten, twenty and forty layers while holding slate size fixed. Figure~\ref{fig:capacity} reports recall at ten, twenty and forty layers. The forty-layer cells also differ in batch size and warmup, and the repaired forty-layer cell uses three repair rounds instead of one, so these curves do not isolate the effect of capacity.

We next ask whether the slate axis becomes more valuable as the slate grows. Because the Amazon categories dataset cannot accommodate this question, we vary $m$ over a tenfold range on the internal corpus (Table~\ref{tab:m-progression}). The table supports two distinct comparisons. DiffROS versus the autoregressive decoder compares the two factorizations with no duplicate prevention in either decoder. The remasked versus unremasked comparison instead adds duplicate repair to DiffROS.

For per request hit rate, the DiffROS--autoregressive margin increases monotonically across the sweep, while the deduplication margin remains flat. Both margins appear to increase for recall at $m$, but we attribute the recall growth to the duplicate ceiling on recall at $m$ (a slate with $k$ distinct identifiers recovers at most $k$ targets), not to a second deduplication result. In particular, the DiffROS--autoregressive margin grows against a decoder that no longer responds to slate size. At a hundred slots, the autoregressive decoder without a no-repeat mask returns between two and two and a half distinct identifiers, as it does at ten, while paying three hundred forward passes for the hundred.

An additional evaluation of the same $m = 100$ checkpoints adds duplicate handling to both decoders (Appendix~\ref{app:additional}): a last-level no-repeat mask for the autoregressive decoder, which adds no forward pass, and three repair rounds with exclusion for DiffROS. Without duplicate prevention in either decoder, DiffROS reaches $3.32\times$ [3.22, 3.43] the greedy autoregressive recall@100 in that evaluation. With duplicate handling in both, DiffROS reaches $1.28\times$ [1.26, 1.31] the recall@100 and $1.23\times$ [1.22, 1.25] the hit rate of masked greedy decoding, the strongest of four autoregressive decodings we evaluated, at twelve rather than three hundred sequential passes and about twelve times the position evaluations. The masked autoregressive decoder nevertheless exceeds DiffROS without repair on recall@100 ($1.81\times$ [1.77, 1.86]) and leads every DiffROS configuration in the top ten. DiffROS with repair leads the masked decoder on both recall@100 and hit@100, and without repair a sampled first level reaches the highest hit@100 in this comparison ($1.27\times$ masked greedy decoding, at lower recall@100).

\begin{table}[tb]
\centering
\footnotesize
\caption{Scaling in slate size for both slate factorizations at every $m$ for same decoder size. We read hit rate and recall at cutoff $m$. Valid is the share of distinct predicted identifiers, pooled over requests, that resolve to an item.}
\label{tab:m-progression}
\setlength{\tabcolsep}{5pt}
\begin{tabular}{rlrrrrr}
\toprule
$m$ & Arm & Hit rate & Recall & dist & NFE & valid \\
\midrule
10 & Autoregressive slate & .2131 & .034097 & 2.13 & 30 & .8243 \\
& DiffROS & .2358 & .046339 & 4.21 & 3 & .8330 \\
& DiffROS + remasking & .2821 & .063514 & 9.26 & 12 & .7947 \\
\midrule
30 & Autoregressive slate & .2569 & .014291 & 2.16 & 90 & .8304 \\
& DiffROS & .3200 & .029532 & 8.32 & 3 & .8205 \\
& DiffROS + remasking & .3892 & .047848 & 21.25 & 12 & .7780 \\
\midrule
50 & Autoregressive slate & .2832 & .010348 & 2.34 & 150 & .8303 \\
& DiffROS & .3822 & .025823 & 13.63 & 3 & .7868 \\
& DiffROS + remasking & .4576 & .045383 & 37.37 & 12 & .7452 \\
\midrule
100 & Autoregressive slate & .3059 & .006203 & 2.32 & 300 & .8401 \\
& DiffROS & .4334 & .018366 & 17.02 & 3 & .7858 \\
& DiffROS + remasking& .5255 & .038006 & 60.09 & 12 & .7260 \\
\bottomrule
\end{tabular}
\end{table}

\begin{figure}[tb]
\centering
\includegraphics[width=\linewidth]{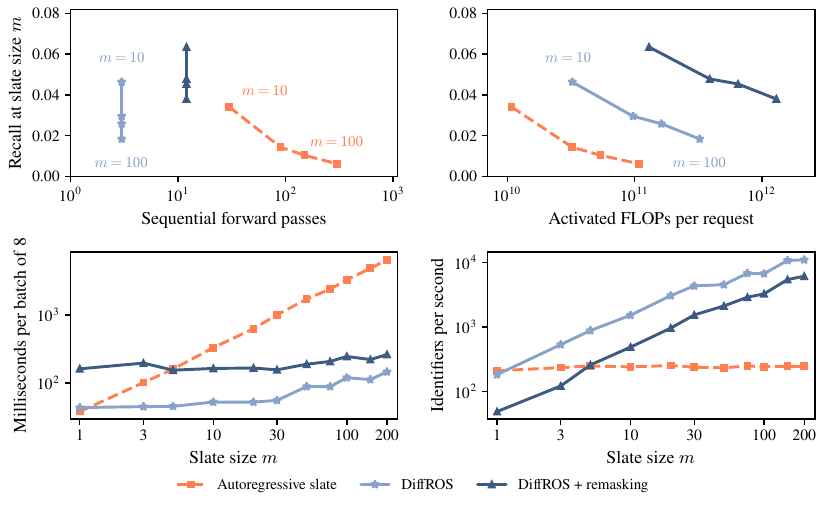}
\caption{Accuracy against two compute cost axes on the internal corpus (top), and a decode benchmark against slate size (bottom). At the top, we plot each decoder at $m = 10$, $30$, $50$, and $100$, and one decoder per panel carries the endpoint labels. The top-right axis is analytic and omits attention; the text describes the decode benchmark.}

\label{fig:cost}
\end{figure}

We analyze decoder compute cost along two relevant dimensions in Figure~\ref{fig:cost}. In sequential depth, measured by the number of dependent decoding steps, DiffROS remains flat as slate size grows, while the autoregressive decoder grows as $3m$. Activated-parameter compute, excluding attention, grows linearly for every decoder, with DiffROS a constant multiple above. The lower panels show the same tradeoff, where slate size becomes parallel width. The lower panels time the three decoding procedures with an untrained small encoder-decoder on a synthetic catalogue of 2{,}048 items with four-level identifiers and trie-constrained decoding, per batch of eight requests (median of timed calls after two warm-up calls; fp32; key-value cache for the autoregressive decoder and cross-attention key-value cache for DiffROS).

Duplicate prevention need not add passes to the autoregressive decoder: the no-repeat mask above adds none. These results characterize computational structure, but not production scale wall clock cost. We report no production scale wall clock measurement. In Appendix~\ref{app:ablations} we report denoising depth, repair rounds and the reopening rule trade forward passes against duplicates at decode time.

\subsection{Analysis of the Order Aware Metric}

We next investigate whether the commonly reported metrics distinguish slate quality from properties of individual predictions. To isolate the scoring rule, we evaluate the same outputs both with the commonly implemented order aware metric and by crediting each target only once. Under the standard implementation, a repeated correct prediction receives credit at every occupied rank. Consequently, three distinct correct items and one correct item repeated three times both receive a perfect $\mathrm{nDCG}@3$.

This scoring rule reorders the decoders. The autoregressive slate decoder ranks best despite having the worst recall of the four decoders. Its collapse onto a repeated item is the open catalog counterpart of the duplicate failure mode reported for a directly converted block diffusion decoder \citep{diffgr2}. We attribute this result to arithmetic rather than behavior, since it emits about two and a half distinct identifiers across thirty slots, allowing each correct item to receive credit at roughly a dozen ranks, whereas beam emits thirty distinct identifiers and receives credit once per item. Crediting each target once returns beam to the top, as shown in Table~\ref{tab:duplicates}. Across three independent rounds, the inflation tracks each decoder's duplicate rate.

\begin{table}[tb]
\centering
\footnotesize
\caption{Duplicate accounting in $\mathrm{nDCG}@30$. The duplicate safe $\mathrm{nDCG}^{\dagger}$ credits each target once. Bimodal target, relevance keyed, $m = 30$. Rows are ordered by recall.}
\label{tab:duplicates}
\setlength{\tabcolsep}{4pt}
\begin{tabular}{lrcrcrcr}
\toprule
Arm & nDCG & rank & $\mathrm{nDCG}^{\dagger}$ & rank & Recall & rank & dup \\
\midrule
Beam over one item & .14037 & 3 & .14037 & 1 & .085372 & 1 & .0000 \\
DiffROS ($r{=}3$) & .06148 & 4 & .05586 & 2 & .029734 & 2 & .3009 \\
DiffROS ($r{=}0$) & .14091 & 2 & .04360 & 4 & .017602 & 3 & .7908 \\
Autoregressive slate & .21917 & 1 & .05000 & 3 & .013840 & 4 & .9195 \\
\bottomrule
\end{tabular}
\end{table}

Neither column, however, isolates how a decoder arranges its slate. Both are modular in the sense of Section~\ref{sec:modularity}. They score items separately, reflect an arrangement only through rank weights, and are dominated by hit count. We therefore use the half split from Section~\ref{sec:setup}, which conditions on retrieval, so an item that a decoder never recovered enters neither half. For a fixed recovered set, this instrument responds only to order, and shuffling DiffROS's own slate reduces its gap almost to zero.

\subsection{Ordering Conditioned on Retrieval}
\label{sec:ordering}

Table~\ref{tab:matched} reports each decoder's own-slate gap. Because each gap is computed over the items that decoder recovered, we also compare decoders on shared units in an additional evaluation (Appendix~\ref{app:additional}). On target first-level codes that both decoders emit, DiffROS orders the two target halves better than beam: the cross-half pair-accuracy difference is $+.103$ [.086, .119] without repair and $+.099$ [.083, .114] with repair, and, with repair, $+.131$ [.101, .159] on codes whose targets lie in one half. At exact identifiers the cross-half comparison is inconclusive (the overall gain there comes mostly from pairs of targets with tied relevance; Appendix~\ref{app:additional}), and against the autoregressive decoder the shared-unit comparison is inconclusive. Without repair, first-level codes are predicted in parallel from the request and the slot, so the advantage is consistent with slot-position conditioning, which beam over one item does not receive. Beam still leads at every retrieval cutoff. A second instrument measures a different axis using a measured corpus average as its reference. On it, each decoder's own split has the favorable sign (Appendix~\ref{app:secondaxis}).

\section{Conclusion}
\label{sec:conclusion}
Most prior diffusion decoders in generative retrieval denoise identifier tokens for one next item and assemble a list from beams, while residual quantizer identifiers are ordered by construction, so predicting their levels in parallel fights the tokenizer. Slate slots are exchangeable apart from target order. We transposed the axes on which a diffusion decoder works, so DiffROS keeps the level axis sequential and parallelizes the slot axis, making decoding depth constant in slate size.

In the additional evaluation, DiffROS orders the two halves of the target better than beam search on shared first-level codes, while at exact identifiers the comparison is inconclusive (Section~\ref{sec:ordering}). When neither decoder prevents duplicates, its advantage over the autoregressive slate decoder grows monotonically with slate size (Table~\ref{tab:m-progression}). At the largest slate size measured, DiffROS recovers close to three times as many targets. With duplicate handling in both decoders, DiffROS with repair keeps its full-slate lead over the masked, non-repeating autoregressive decoder at twelve passes against three hundred, while that decoder leads in the top ten (Appendix~\ref{app:additional}). Without a no-repeat mask, the autoregressive slate decoder returns between two and two and a half distinct identifiers whatever slate size it is asked for.

Once visible, this structure makes decoding a control chosen after training. Denoising steps, repair rounds, and slot reopening are decode-time choices from one checkpoint, so the tradeoff between duplicates and forward passes is set at inference. DiffROS also holds depth flat as the slate grows while autoregressive decoding grows linearly; on the internal corpus at a slate of one hundred, it uses three forward passes against three hundred in Figure~\ref{fig:cost}.

Generative retrieval makes the decoder responsible for both finding items and arranging them, and the standard objectives observe the second only through per-item rank weights. Expected $\mathrm{recall}@K$ and $\mathrm{nDCG}@K$ are sums of independent item scores, so they discard every relation between two selected items. No term coupling two slots can change the optimum. A next-item decoder with an item-isolated mask estimates exactly this per-item marginal, making beam search over one item aligned with evaluation by construction. It wins on the internal corpus at equal or lower sequential decoding depth, as Section~\ref{sec:modularity} predicts (Table~\ref{tab:matched}).

The result made us inspect what the order-aware metric counts. It credits a repeated correct prediction at every rank it occupies, so three distinct correct items and one correct item repeated three times both earn a perfect $\mathrm{nDCG}@3$. Crediting each target once returns beam to the top of Table~\ref{tab:duplicates}, and the inflation tracks each decoder's duplicate rate.

\subsection*{Limitations and future work}
DiffROS's training activations are roughly four times the autoregressive decoder's, since it retains all four masked view passes through the denoising loop. Our compute cost claims are bounded from the other side too. Kernel level work achieves an order of magnitude latency reduction at zero quality loss on exactly the query shape an autoregressive slate decoder presents, so a factorization level claim should be discounted by what a compiler already provides \citep{grace}. Counting forward passes also omits per-pass compute cost. A level-wise parallel decoder without diffusion masking, duplicate removal by a fixed reassignment rule alone, and a position-aware control without cross-slot attention remain future work; we present repair as a practical benefit of our design.

\label{endmain}
\bibliographystyle{plainnat}
\bibliography{references}
\clearpage
\beginappendix
\section{What each instrument can reward}
\label{app:tables}

Every claim in this paper is made through some instrument, and no instrument in this setting
is unqualified. Table~\ref{tab:instruments} collects them with the qualification that travels
with each. The grouping is by modularity, which decides whether an instrument can respond to a
slate rather than to its items separately. A modular set function is a sum of per item terms, so it cannot reward which items occur together. Modularity therefore decides what an instrument can reward. The upper block scores each item independently, so
by the argument of Appendix~\ref{app:modularity} it is maximized by ranking items on their
marginals and cannot reward structure across slots, while each entry in the lower block is not a sum of per item terms and can in
principle respond to arrangement, at the tradeoff stated beside it.

A separate demand arises when emitted identifiers do not resolve to catalog items. Between $73$ and $84$ percent of distinct predicted identifiers, pooled over requests, resolve to a real item. This behavior is not an artifact of undertraining, and it is not flat in slate size. The asymmetry between decoders therefore matters for any diversity claim.

\begin{table}[!ht]
\centering
\footnotesize
\caption{Instruments and their qualifications. Mod. states whether the instrument is modular.}
\label{tab:instruments}
\begin{tabular}{p{3.1cm}p{1.05cm}p{2.9cm}p{5.05cm}}
\toprule
Instrument & Mod. & What it can see & Qualification \\
\midrule
Recall at cutoff $K$ & yes & set overlap; duplicates collapse in it & none; a population mean \\
Duplicate safe nDCG at $K$ & yes & sorting, not coupling & the common implementation inflates with a decoder's duplicate rate \\
\midrule
Hit rate at slate size $m$ & no & at least one correct item per request & levels not comparable across $m$; cross decoder ratio at fixed $m$ only \\
Target slot half split & no & ordering among recovered items & duplicate weighted; cross-decoder differences descriptive only; decoders compared on shared units (Appendix~\ref{app:additional}) \\
Cross-half pair accuracy on shared units & no & order of target units both decoders emit & additional evaluation, bimodal $m = 30$ only; exact-identifier and autoregressive comparisons inconclusive (Appendix~\ref{app:additional}) \\
Kendall's $\tau$; perfect match ratio & no & rank agreement on exactly recovered items & basis proportional to recall, so not comparable across decoders \\
$\alpha$-nDCG; subtopic recall at $K$ & no & diversity among retrieved items & sums over retrieved items, so a retrieval deficit dominates \\
Valid emission rate; distinct identifiers per slate & n/a & whether an emission resolves to an item & deterministic sample of at most $50$k distinct identifiers, decoder asymmetric; distinct counts identifiers, not posts \\
\bottomrule
\end{tabular}
\end{table}

\section{The full modularity argument}
\label{app:modularity}

In Section~\ref{sec:modularity}, we state the property and its consequence, and here we give the algebra behind them. This is the finite cutoff form of a known result \citep{robertson1977,chenkarger2006,gordonlenk1992}.

We fix a request and write $V$ for the catalog and $G \subseteq V$ for the request's ground truth target set. The set $G$ is random, satisfies $|G| \geq 1$, and may have any joint law. At cutoff $K$, we score the set $S \subseteq V$ of the first $K$ distinct items from the decoder, using $\mathrm{recall}@K(S) = |S \cap G| / |G|$. Linearity of expectation then gives
\[
\mathbb{E}\!\left[\mathrm{recall}@K(S)\right] \;=\; \sum_{i \in S} w_i,
\qquad
w_i \;=\; \mathbb{E}\!\left[\mathbf{1}\{i \in G\} \,/\, |G|\right].
\]
The expected objective is therefore modular in $S$, since its value is the sum of a separate weight for every item in $S$. Maximizing this modular function under $|S| \leq K$ is equivalent to maximizing it over a uniform matroid, and the solution contains the $K$ largest $w_i$. The univariate marginal $w_i$ integrates all dependence among the elements of $G$ into a separate weight for each item. This dependence is therefore invisible to both the objective and its maximizer.

Sorting by rank does not alter this conclusion. We let $d_j = 1/\log_2(j+1)$ denote the discount at rank $j$, and we let $v_i = \mathbb{E}[\, g(i; G) / Z(G) \,]$. Here the gain $g$ and ideal DCG $Z$ depend only on $G$. For ordered tuples $\pi$ of $K$ distinct items,
\[
\mathbb{E}\!\left[\mathrm{nDCG}@K(\pi)\right] \;=\; \sum_{j=1}^{K} d_j \, v_{\pi(j)} ,
\]
and the rearrangement inequality assigns the $K$ largest $v_i$ in decreasing order. The same per item marginal therefore determines both the set and its ordering. A rank discount makes the metric sensitive to sorting, but not to which items are selected together.

We can avoid the argument through a utility that is not a sum of per item terms, or through a constraint that is not a uniform matroid. This is the axis on which the argument above does not apply to a joint decoder.

\section{The masked diffusion construction on a two axis canvas}
\label{app:construction}

Section~\ref{sec:method} states the forward process and the bound. This appendix specifies the
reverse process and the two departures of our training objective from the bound. Appendix~\ref{app:estimates} then turns to what each factorization estimates. This is the standard masked diffusion construction
\citep{d3pm,mdmsimple,mdlm,ouclean,llada} applied to a two axis canvas.

\subsection*{Forward and reverse process}

Let $u$ denote the encoded request and $x_0 \in \mathcal{V}^{m \times C}$ the clean canvas, with
$x_0^{j\ell}$ denoting the token at slot $j$ and identifier level $\ell$. Equation~\eqref{eq:forward}
defines the forward process, in which each position is independently replaced by $\mathrm{M}$ with
probability $\pi_\ell(t)$. Thus, $x_1$ is fully masked and $x_0$ is fully observed. For $0 \leq s < t \leq 1$, the reverse transition of each coordinate is
\begin{equation}
\label{eq:reverse}
q_{s|t}\!\left(x_s^{j\ell} \mid x_t\right) =
\begin{cases}
1, & x_t^{j\ell} \neq \mathrm{M},\; x_s^{j\ell} = x_t^{j\ell},\\[4pt]
\dfrac{\pi_\ell(s)}{\pi_\ell(t)}, & x_t^{j\ell} = \mathrm{M},\; x_s^{j\ell} = \mathrm{M},\\[8pt]
\left(1 - \dfrac{\pi_\ell(s)}{\pi_\ell(t)}\right) q_{0|t}\!\left(x_s^{j\ell} \mid x_t\right),
& x_t^{j\ell} = \mathrm{M},\; x_s^{j\ell} \neq \mathrm{M},\\[8pt]
0, & \text{otherwise.}
\end{cases}
\end{equation}
A resolved position remains fixed. A masked position remains masked with probability
$\pi_\ell(s)/\pi_\ell(t)$ and is otherwise sampled from the data prediction $q_{0|t}$. Setting
$\pi_\ell(t) = t$ gives the isotropic transition, for which the surviving mask fraction is $s/t$
\citep{llada}. Under the level ordered schedule, the ratio is one at every level except the level
currently being resolved. The reverse process therefore commits one level at a time across all
slots. Sampling each masked coordinate independently from these marginals defines the model's reverse distribution; it equals the true reverse conditional of the data only when the slots revealed together are conditionally independent.

\subsection*{The data prediction is time free}

The network needs to estimate only $q_{0|t}$. At every masked position,
\begin{equation}
\label{eq:timefree}
q_{0|t}\!\left(x^{j\ell} \mid x_t\right) \;=\; p_{\mathrm{data}}\!\left(x_0^{j\ell} \mid u,\, x_t^{\mathrm{UM}}\right),
\end{equation}
where $x_t^{\mathrm{UM}}$ denotes the unmasked entries of $x_t$ \citep{ouclean}. By construction,
these entries retain their values from $x_0$. The conditional thus depends on $t$ only through the
set of unmasked positions, not through $t$ itself. This argument does not require a shared rate
across positions and therefore applies unchanged to a per level schedule. Two practical
consequences follow. The mask predictor requires no time input. Moreover, the number of denoising
steps is a decode time choice that requires no retraining. Consequently, $T$ can be swept for a
fixed checkpoint, whereas $m$ cannot, because changing $m$ changes which slot embeddings receive gradient.

\subsection*{The bound and the departures of our training objective}

For the isotropic schedule $\pi_\ell(t) = t$, the masked cross entropy in
Equation~\eqref{eq:elbo} upper bounds the negative log likelihood of the slate conditioned on the
request:
\begin{equation}
\label{eq:bound}
-\,\mathbb{E}_{(u,x_0)}\!\left[\log p_\theta(x_0 \mid u)\right] \;\leq\; \mathcal{L}(\theta),
\end{equation}
which is the conditional masked diffusion bound \citep{mdmsimple,mdlm,ouclean,llada}. Our training objective departs from this bound in two ways.

First, we do not sample training masks from Equation~\eqref{eq:forward}. Training uses the on
policy scheme of Equation~\eqref{eq:ocn} \citep{diffgrm}, in which the
model selects the masked set, so the induced mask distribution depends on $\theta$.
Equation~\eqref{eq:bound} requires a forward process fixed independently of the parameters. We
therefore do not claim that it bounds the objective we optimize. We adopt this scheme from a
decoder paired with a tokenizer whose levels are independent, whereas ours are residual.

Second, the loss averages over a small number of nested views instead of a single sample of $t$.
This departure can be reduced in two ways, and one changes the objective. Averaging internally
normalized views exactly recovers the $1/t$ weighting of Equation~\eqref{eq:elbo}, because the
induced weight of each position is inversely proportional to the number of masked positions in its
view. Our default on the internal corpus instead weights every supervised position equally. This
choice flattens the weighting and therefore departs from the bound. We retain it because it
measured better on that corpus. The resulting objective is no longer the likelihood bound in
Equation~\eqref{eq:bound}.

\section{What each factorization estimates}
\label{app:estimates}

Appendix~\ref{app:construction} gives the construction. This appendix draws its consequences:
what slot exchangeability implies for the identity-assignment likelihood, what quantity each of the three
attention masks asks the model to estimate, and why remasking is a selector choice rather than
a transition of the reverse process.

\subsection*{Slot exchangeability makes the identity-assignment likelihood one term of a larger objective}

The canvas axes differ in both structure and symmetry. Identifier levels are residual and admit no
permutation. When the target is a set rather than a list, slots admit $m!$ permutations. If the
target is the set $S$ with $|S| = m$, the relevant quantity for a set valued task is
\begin{equation}
\label{eq:permutation}
p_\theta(S \mid u) \;=\; \sum_{\sigma \in \mathfrak{S}_m} p_\theta\!\left(x_0^{\sigma} \mid u\right),
\end{equation}
where $x_0^{\sigma}$ assigns the elements of $S$ to slots according to $\sigma$. The negative log likelihood of the identity assignment, $-\log p_\theta(x_0^{\mathrm{id}} \mid u)$, retains only the term $\sigma = \mathrm{id}$. It therefore upper bounds the set negative log likelihood, with gap
$\log\!\left(\sum_{\sigma} p_\theta(x_0^{\sigma} \mid u) \big/ p_\theta(x_0^{\mathrm{id}} \mid u)\right)$,
which is at most $\log m!$ when the identity assignment is the most likely one. Our position-wise training loss is a surrogate for this quantity, not a bound on it (Appendix~\ref{app:construction}). Replacing the sum
with its largest term yields the matching objective optimized by set prediction architectures.

This formulation yields a testable consequence. The gap is small exactly when
one assignment dominates the sum. For a target with substantive order, as in the bimodal
construction of Section~\ref{sec:setup}, the identity assignment is correct by construction, so we expect it to dominate and the gap to close. For a target formed as a ranked list by a pointwise scorer, adjacent
ranks induce nearly identical conditionals, the terms in Equation~\eqref{eq:permutation} nearly
coincide, and the gap approaches its $\log m!$ ceiling. That ceiling reflects the
interchangeability of the slots rather than structure a matching objective could recover: when
every assignment is equally good, matching has nothing to choose between. Our measurements include
both regimes. The formulation explains why one regime was not expected to reward a matching loss.

\subsection*{What each factorization estimates}

The three masks in Section~\ref{sec:method} do not define three decoders for the same distribution.
They estimate different objects. This distinction explains why a next item decoder read out with
beam search is a strong baseline.

Consider the item isolated mask $I_m \otimes \mathrm{tril}(C)$, trained without a slot embedding or
positional term. Position $(j,1)$ attends only to itself and receives a token that is identical for
every $j$. Its logits therefore do not depend on $j$. The same property holds at every level,
conditioned on the prefix. The loss for each request becomes
\begin{equation}
\label{eq:mle}
\sum_{j=1}^{m} \sum_{\ell=1}^{C}
\mathrm{CE}\!\left(f_\ell\!\left(u, c_{<\ell}^{\,j}\right),\, c_\ell^{\,j}\right),
\end{equation}
a sum of $m$ identical terms evaluated on $m$ distinct targets. Its minimizer is the empirical
distribution over the $m$ target items, factorized along the identifier. This decoder therefore
performs maximum likelihood estimation of one categorical $p(\text{item} \mid u)$ using $m$
samples per request. A beam of width $m$ returns its top $m$ modes, subject to the pruning loss
noted in Section~\ref{sec:modularity}. Section~\ref{sec:modularity} further shows that the reported
metrics reward top $K$ under precisely this marginal. The baseline is therefore aligned with the
evaluation by construction.

Beam search also requires $C$ forward passes for any width and slate size. Thus, sequential depth $mC$ arises from the slate factorization rather than from autoregression itself \citep{ogr}. Counting forward passes therefore favors beam. Comparison with an autoregressive decoder that has not been kernel profiled or given a lossless acceleration pass also favors beam \citep{grace,atspeed,sangam}.

The autoregressive slate mask $\mathrm{tril}(mC)$ estimates a different object, $m$ rank
conditionals $p(\text{item at slot } j \mid u, \text{slots } < j)$, each from one sample. Selecting
one argmax per slot recovers a slate only when these conditionals differ. If they nearly coincide,
and the catalog remains open so that no mechanism masks an item already emitted by the decoder,
their argmaxes also coincide. This is the absorbing state reported in Section~\ref{sec:results}.
Under this formulation, it follows from the quantity that the mask asks the model to estimate,
rather than from a failure of the decoder.

\subsection*{Remasking as a selector choice}

A repair step that reopens committed positions is specified by the set of positions it reopens.
Let $\hat{x}$ denote the current prediction and $c$ its per position confidence. Three selectors
appear in the literature and in our decoders. Equation~\eqref{eq:reverse} never reopens a resolved position, so every selector below, uniform selection included, is a decode-time repair operator rather than a transition of the reverse process.
Lowest confidence selection, $R = \arg\min_c$, is the standard heuristic. Our selector instead
reopens the redundant slot:
\begin{equation}
\label{eq:selector}
R \;=\; \left\{\, j \;:\; \exists\, j' \neq j,\; \hat{x}^{j} = \hat{x}^{j'},\; c^{j} < c^{j'} \right\},
\end{equation}
reopened at every level of the slot, with the emitted identifier excluded from the reprediction.
This mechanism reflects the domain rather than the decoder. In text, a repeated token is genuinely
improbable, so confidence incidentally detects redundancy and the second selector suffices. On a
slate, the repeated item is the mode and thus occupies the highest confidence slot. A confidence
keyed selector consequently reopens the positions least in need of repair while preserving the
duplicates. The last two selectors also condition on the realized sample rather than on $t$.

\section{A second ordering axis with a measured reference}
\label{app:secondaxis}

For the half split from Section~\ref{sec:setup}, we can use the teacher's relevance score instead of the target's index. On the relevance keyed target, we measure the mean relevance of the items each decoder recovered and split them at that decoder's own midpoint. The favorable direction reverses. A higher first half is the good direction here, which is the opposite of the target slot instrument, and a well ordered decoder places its higher relevance recoveries in its first half.

Under this self split, DiffROS separates its halves by $+0.273$ and beam by $+0.049$ (Table~\ref{tab:secondaxis}). DiffROS's second half is $.4990$, essentially equal to the corpus average, whereas beam's second half is $.6597$, well above that reference. We constructed the instruments at different times, and they operate along different axes and use different references. One uses a measured shuffle null, and the other uses a measured corpus average. Both instruments give each decoder's own split the favorable sign, consistent with Section~\ref{sec:ordering}; because each gap is computed over a different recovered set, we do not compare magnitudes across decoders.

We interpret only the sign of each decoder's own split: subtracting within a decoder removes its absolute relevance level but not the composition of its recovered set, so magnitudes are not compared across decoders. DiffROS emits 20.97 distinct identifiers of thirty, compared with beam's 30.00. The averages therefore cover sets with different sizes and compositions. A decoder that recovers only identifiers for which it is confident may, by construction, select an easier subsample. DiffROS also has higher absolute relevance than beam in the first half, with $.7722$ against $.7091$. We see this difference in the measurements, but it is precisely the comparison that the confound prevents us from emphasizing.

\begin{table}[!ht]
\centering
\footnotesize
\caption{The relevance axis order instrument at $m = 30$.}
\label{tab:secondaxis}
\setlength{\tabcolsep}{6pt}
\begin{tabular}{lrrrr}
\toprule
Arm & first half & second half & gap & ratio \\
\midrule
Beam over one item & .7091 & .6597 & $+0.049$ & 1.07$\times$ \\
DiffROS ($r{=}3$) & .7722 & .4990 & $+0.273$ & 1.55$\times$ \\
\bottomrule
\end{tabular}
\end{table}

\section{Decode time ablations}
\label{app:ablations}

Denoising depth, repair rounds and the choice of which slot to reopen are all set at
decode time, so they can be studied on a single trained checkpoint. This appendix reports that study.

We investigate how denoising depth, repair rounds, and the choice of reopened slots affect inference when model fitting is held fixed. All results in this section use one trained checkpoint, with the same weights for denoising, repair, and decisions about which slots to reopen. On Amazon repair improves recall on all three categories, though by far less than on the internal corpus.

We find that which slots are reopened matters as much as the number of repair rounds. At a matched budget of six forward passes, reopening the redundant slot yields $.00922$, whereas reopening the least confident slot yields $.00767$, despite identical weights. Within a slate, the repeated item is the mode and therefore has the highest confidence. A confidence keyed selector instead reopens items that are unique but uncertain, leaving duplicates unchanged.

Relative to decoding without repair, repair improves recall at every slate size in Table~\ref{tab:m-progression}, from $37$ percent at $m=10$ to $107$ percent at $m=100$.

Additional rounds exhibit the same pattern, with the effect saturating early. Three rounds attain $91$ percent of the recall achieved by ten rounds at $36$ percent of the compute cost, requiring twelve forward passes rather than thirty three. Beyond this point, each additional round primarily removes duplicates that no longer contribute recall.

\section{Additional evaluation with duplicate-aware autoregressive decoding}
\label{app:additional}

With duplicate handling in both decoders, DiffROS with three repair rounds keeps its full-slate lead over the strongest of four autoregressive decodings, which leads in the top ten; on shared first-level codes, DiffROS orders the two halves of the target better than beam search. We re-evaluate the $m = 100$ checkpoints of Table~\ref{tab:m-progression} and the relevance-keyed checkpoints of Table~\ref{tab:matched}, without retraining, on a separate held-out evaluation day. Recall and hit rates differ from Tables~\ref{tab:matched} and~\ref{tab:m-progression} because the evaluation day differs, so we compare decoders only within this evaluation; the paper's tables are unchanged. Intervals use a paired request bootstrap with 2{,}000 resamples and 95\% percentiles; they cover request sampling only (one trained model per decoder). At an item's last identifier level, the no-repeat mask masks codes that would complete an identifier already in the slate, with no extra forward pass. Repair uses three rounds; each reopens slots holding a repeated identifier and re-predicts them while excluding that identifier (``exclusion''). First-level sampling uses temperature 1 at the first identifier level, argmax below, and one seeded draw (we restrict sampling to the first level to limit invalid multi-level identifiers; deeper-level sampling was not evaluated). DiffROS slates at $m = 100$ are sorted by first-level confidence; bimodal ordering uses slot order. Validity is the share of a deterministic sample of at most 50k distinct predicted identifiers, pooled over requests, that resolve to an item; it is not comparable across rows with very different numbers of distinct identifiers.

\renewcommand{\thetable}{G\arabic{table}}
\renewcommand{\theHtable}{G.\arabic{table}}
\setcounter{table}{0}
\begin{table}[!ht]
\centering
\scriptsize
\caption{Additional evaluation at $m = 100$ (natural target). Distinct counts first occurrences per slate. Valid is pooled over distinct predicted identifiers (see text).}
\label{tab:additional-natural}
\setlength{\tabcolsep}{2pt}
\begin{tabular}{p{3.85cm}rrrrrrrr}
\toprule
Decoder & Passes & Recall@1 & Recall@10 & Recall@100 & Hit@10 & Hit@100 & \shortstack{Distinct\\per slate} & Valid \\
\midrule
Autoregressive, greedy & 300 & .001409 & .002505 & .002627 & .1729 & .1769 & 2.10 & 82.4\% \\
Autoregressive, greedy + no-repeat mask & 300 & .001409 & .006914 & .015823 & .2598 & .3324 & 100 & 62.9\% \\
Autoregressive, sampled first level & 300 & .000954 & .002907 & .003272 & .1883 & .1997 & 38.15 & 24.0\% \\
Autoregressive, sampled first level + mask & 300 & .000947 & .005492 & .013199 & .2327 & .3037 & 100 & 36.1\% \\
DiffROS, no repair & 3 & .000982 & .002605 & .008732 & .1722 & .3127 & 17.14 & 78.2\% \\
DiffROS, sampled first level, no repair & 3 & .001517 & .003209 & .012116 & .2187 & .4209 & 58.51 & 69.3\% \\
DiffROS, three repair rounds & 12 & .000350 & .002137 & .020273 & .1256 & .4092 & 60.76 & 73.9\% \\
\bottomrule
\end{tabular}
\end{table}

\noindent Paired ratios (95\% CI):
\begin{center}
\footnotesize
\setlength{\tabcolsep}{3pt}
\begin{tabular}{p{7.5cm}cc}
\toprule
Comparison & Recall@100 & Hit@100 \\
\midrule
No duplicate prevention: DiffROS no repair / AR greedy & 3.32 [3.22, 3.43] & 1.77 [1.73, 1.80] \\
Both sample the first level, no prevention: DiffROS / AR & 3.70 [3.63, 3.78] & 2.11 [2.07, 2.14] \\
Duplicate handling in both: DiffROS three repair rounds / AR greedy + mask & 1.28 [1.26, 1.31] & 1.23 [1.22, 1.25] \\
Duplicate handling in both: DiffROS three repair rounds / AR sampled + mask & 1.54 [1.50, 1.57] & 1.35 [1.33, 1.37] \\
AR greedy + mask / DiffROS no repair & 1.81 [1.77, 1.86] & 1.06 [1.05, 1.08] \\
DiffROS sampled, no repair / AR greedy + mask & 0.77 [0.75, 0.78] & 1.27 [1.25, 1.28] \\
\bottomrule
\end{tabular}
\end{center}

The mask raises greedy autoregressive recall@100 six-fold (four-fold with first-level sampling) at no extra pass; its additional identifiers lie under the same 1.40 distinct (level-1, level-2) code prefixes per slate as without the mask (post hoc).

At exact identifiers the overall gain comes mostly from pairs of targets with tied relevance, which the target orders by identifier (post hoc), and identifier-level comparisons against the autoregressive decoder have too few eligible requests to estimate. We did not evaluate duplicate-aware autoregressive decoding at $m = 30$, catalog-resolved counts of valid distinct items, or decode time for the new configurations.

\begin{table}[!ht]
\centering
\scriptsize
\caption{Ordering on shared units (additional evaluation, $m = 30$). A unit is a target identifier (exact) or a target first-level code (first level) that both decoders emit; its position is the first position at which a decoder emits it, and its target value is its target slot, or the mean target slot of the targets carrying that code. Both decoders are scored on the same pairs of units; cross-half pairs have one unit with target value at most 15 and the other above 15. Eligible requests have at least two shared units; the column gives their share of all requests; comparisons with fewer than 500 eligible requests are not estimated. $\Delta$ is DiffROS minus the comparison decoder.}
\label{tab:additional-ordering}
\setlength{\tabcolsep}{3pt}
\begin{tabular}{p{3.7cm}p{1.8cm}rcc}
\toprule
Comparison & Unit & Eligible requests & Cross-half $\Delta$ pair accuracy & Overall $\Delta$ \\
\midrule
DiffROS three repair rounds vs beam & first-level code & 25\% & $+.099$ [.083, .114] & $+.074$ [.063, .086] \\
Same, codes whose targets lie in one half & first-level code & --- & $+.131$ [.101, .159] & --- \\
DiffROS no repair vs beam & first-level code & 24\% & $+.103$ [.086, .119] & $+.076$ [.063, .087] \\
DiffROS three repair rounds vs beam & exact identifier & 5\% & $-.028$ [$-.097$, .033] & $+.045$ [.024, .066] \\
DiffROS no repair vs beam & exact identifier & 2\% & $.000$ [$-.092$, .077] & $+.106$ [.069, .141] \\
DiffROS three repair rounds vs AR & first-level code & 2\% & $+.044$ [$-.008$, .097] & $+.013$ [$-.022$, .048] \\
DiffROS no repair vs AR & first-level code & 2\% & $+.057$ [.000, .114] & $+.017$ [$-.020$, .055] \\
\bottomrule
\end{tabular}
\end{table}

\end{document}